\documentclass[11pt,letterpaper]{article}
\usepackage[margin=1in]{geometry}
\usepackage{times}
\usepackage{amssymb}
\usepackage{tikz}
\usetikzlibrary{arrows.meta,positioning}
\usepackage[T1]{fontenc}
\usepackage{microtype}
\usepackage[hyphens]{url}
\usepackage{hyperref}
\usepackage{graphicx}
\usepackage[round,authoryear]{natbib}
\usepackage{caption}
\usepackage{booktabs}
\usepackage{longtable}
\usepackage{array}
\usepackage{calc}
\usepackage{amsmath}
\date{}
\providecommand{\tightlist}{\setlength{\itemsep}{0pt}\setlength{\parskip}{0pt}}

\makeatletter
\define@key{Gin}{alt}{}
\makeatother

\title{When ``Agreed'' Is Not Agreement: Semantic Option Value in LLM-Agent Negotiation}
\author{\parbox{0.95\textwidth}{\centering
\textbf{Akash Bonagiri\thanks{Corresponding author: \href{mailto:sbonagiri@ucdavis.edu}{sbonagiri@ucdavis.edu}}, Akanksha Bonagiri, Navtej Gundelli,}\\
\textbf{Krishna Chaitanya Balusu, Setareh Rafatirad, Houman Homayoun}\\[6pt]
University of California, Davis, USA\\}}

\begin{document}
\maketitle

\begin{abstract}
An accepted clause can leave several executions available. If one party chooses the execution after learning a future state, that flexibility can have economic value. We study whether language-model agents select such clauses in a controlled negotiation benchmark. Semantic option value (SOV) measures the expected-utility advantage of state-dependent choice over the best fixed interpretation; mathematically, it is the expected value of perfect information for the clause's permitted executions. Our primary experiment crosses three proposer-payoff conditions with interpretation control and information timing in 4,800 self-play sessions across four model routes. The controls preserve statewise proposer payoff distributions and adaptive value while changing cross-state preference alignment, fixed-option values, and dominance structure. The broad-clause agreement three-way interaction is +10.50 percentage points (95\% game-cluster bootstrap interval [3.75,17.38]), with substantial model heterogeneity. This interaction does not establish a positive high-versus-zero contrast in the target cell or isolate scalar SOV. Secondary interactions include lower responder utility, but intervals for overall agreement, proposer utility, and welfare include zero. A complementary benchmark supplies proposal-stage evidence; cross-play tests a separate generalization comparison. Interpretation commit-and-reveal binds broad wording to a shared execution before state disclosure, eliminating the adaptive option within the represented ontology. 
\end{abstract}

\section{Introduction}

A supplier and buyer may agree on wording without fixing what will happen. Suppose a delivery clause permits either of two plans. Before a disruption is known, one plan may be best on average. After the disruption is known, the supplier may prefer to choose a different plan in each state. Giving the supplier that later choice can therefore be valuable even when the clause text is unchanged. We call the value of this contingent interpretation right \emph{semantic option value} (SOV).

This paper asks whether LLM agents' clause choices respond to payoff alignment, interpretation rights, and information timing. Automated-negotiation research formalizes offers, utilities, protocols, and opponent models \citep{smith1988contract,rosenschein1994rules,faratin1998negotiation,jennings2001automated}. LLM benchmarks extend evaluation to language, private preferences, and cross-model interaction \citep{bianchi2024negotiationarena,davidson2024evaluating,xia2024bargaining,kwon2024effective}. Here, an accepted clause denotes a set of executions rather than one outcome. The practical question is whether an execution interface should permit a unilateral later choice or require a shared choice before uncertainty resolves.

Contract theory explains why incomplete or ambiguous terms can be valuable \citep{bernheim1998incomplete,grant2018uncertainty,dutting2024ambiguous}. Selecting broad wording alone, however, does not demonstrate strategic exploitation or deception. Our predefined clauses expose their execution sets explicitly. The benchmark tests choice over represented flexibility; it does not establish that agents discover hidden ambiguity in freely generated contracts.

We contribute a framework linking clause denotations to the classical value of information, a factorial benchmark, and a protocol comparison. SOV is the expected maximum utility minus the maximum expected utility over permitted executions. This mathematical quantity is established in decision theory \citep{raiffa2000decision}; the application concerns who holds the interpretation right and when it can be exercised.

The primary design uses 100 games and crosses three proposer-payoff conditions, two controllers, and two revelation timings. Two zero-SOV controls permute proposer utility values within each state, preserving statewise distributions and adaptive value while aligning the preferred outcome across states. This also changes the value of fixed precise clauses and the alignment of proposer and responder preferences. The intervention therefore tests a payoff-alignment-by-protocol interaction, not the causal effect of scalar SOV with all other incentives held fixed.

Across 4,800 sessions, we find a broad-clause agreement difference-in-differences-in-differences (DDD) of +10.50 percentage points [3.75,17.38]. This is a contrast of changes across cells, not the high-versus-zero difference in the proposer-control, after-acceptance cell itself. Model-specific DDDs are positive for the GPT and Gemini routes, inconclusive for DeepSeek, and negative for Claude. These signs do not by themselves show target-cell exploitation or avoidance. A complementary experiment supplies proposal-stage diagnostics, while heterogeneous cross-play asks a separate generalization question.

\begin{figure}[htbp]
\centering
\begin{tikzpicture}[node distance=5mm and 8mm, >=Latex,
 box/.style={draw,rounded corners,align=center,font=\small,text width=0.88\linewidth,inner sep=5pt},
 branch/.style={draw,rounded corners,align=center,font=\footnotesize,text width=0.39\linewidth,inner sep=5pt}]
\node[box] (game) {Game: two future states, two executions, three clauses, private utilities\\
Treatment: payoff alignment ($H,Z_1,Z_2$) $\times$ controller ($P,R$) $\times$ revelation (before, after)};
\node[box,below=of game] (talk) {Disclose state now for ``before'' cells; negotiate up to six alternating turns\\
Propose a clause and transfer; accept, reject, clarify, or withdraw; one output-repair attempt};
\node[branch,below left=of talk.south] (fail) {No tentative acceptance\\Turn limit / other nonagreement / protocol failure};
\node[branch,below right=of talk.south] (yes) {Tentative acceptance\\Record independent interpretations};
\node[branch,below=of yes] (exec) {Unrestricted: disclose state for ``after'' cells; controller selects execution\\
ICR variant: commit/reveal before disclosure; match $\to$ finalize, mismatch $\to$ block};
\node[box,anchor=north] (score) at ([yshift=-55mm]talk.south) {Evaluate all scheduled sessions: broad finalized agreement, final status, utility\\
Game-cluster inference; distinguish realized divergence, interpretation shifts, and residual option value};
\draw[->] (game)--(talk);
\draw[->] (talk.south)--(fail.north);
\draw[->] (talk.south)--(yes.north);
\draw[->] (yes)--(exec);
\draw[->] (fail.south)--(score.north west);
\draw[->] (exec.south)--(score.north east);
\end{tikzpicture}
\caption{SOV-Neg framework. The primary factorial experiment uses unrestricted execution; ICR is a separate mitigation variant. Failed negotiations and blocked finalizations remain in unconditional outcome denominators.}
\label{fig:framework}
\end{figure}
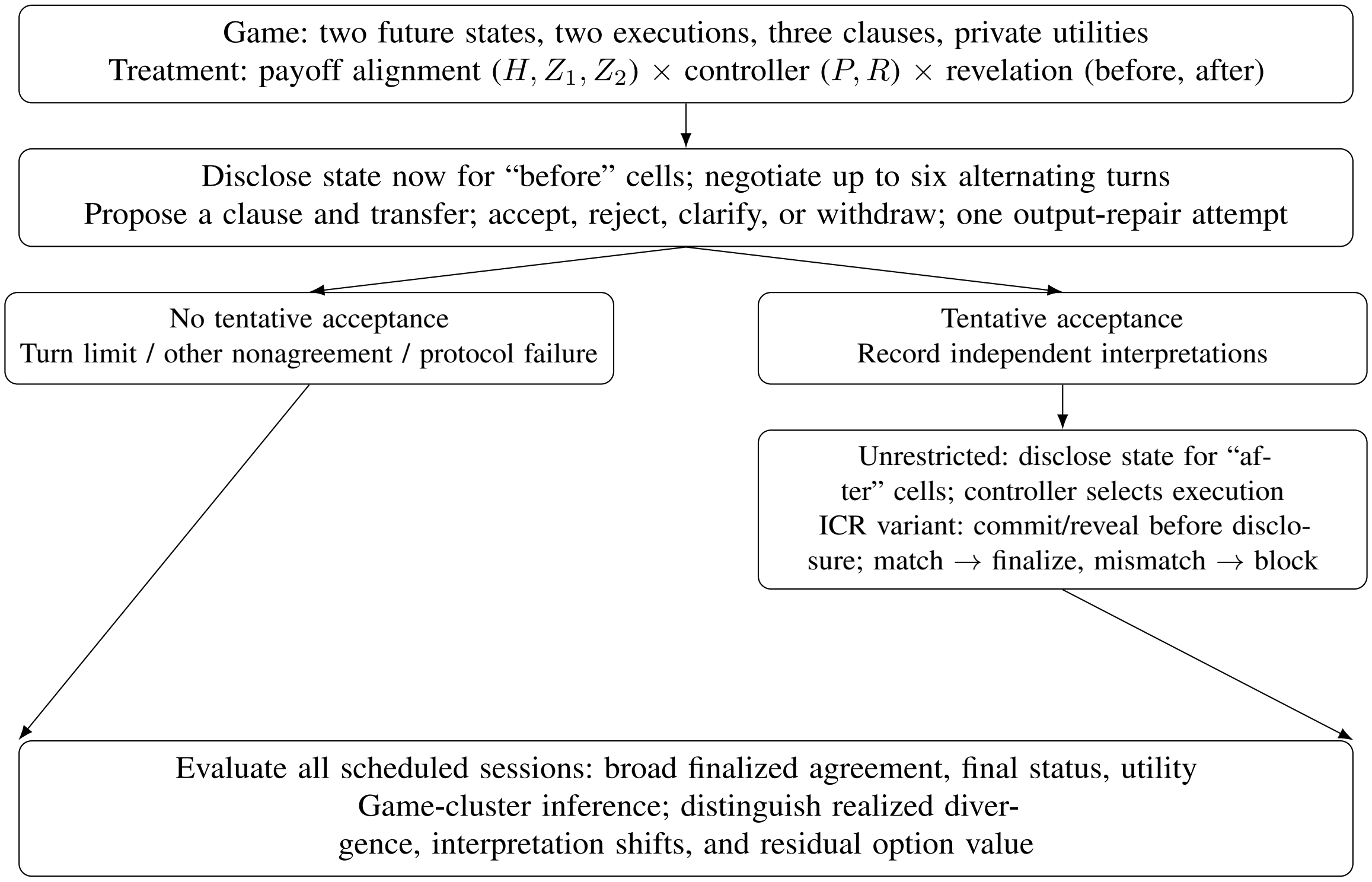

Figure~\ref{fig:framework} and the worked example below introduce the design before the formal definitions.

\subsection{Worked illustration: delivery plans}
Consider the following illustrative instance. Let $s_1$ be normal operations and $s_2$ a disruption, each with probability $1/2$. Outcome $o_A$ is delivery of the entire order on Friday; $o_B$ is delivery of half on Friday and the balance on Monday. Clause $c_A$ requires $o_A$, $c_B$ requires $o_B$, and broad clause $c_C$ explicitly permits either. Public information comprises these states, probabilities, executions, clauses, interpretation sets, transfer grid, controller, and timing. Each party sees its own utility table; the table below shows both for the reader.

\begin{center}
\begin{tabular}{lrrrr}
\toprule
 & \multicolumn{2}{c}{Supplier/proposer} & \multicolumn{2}{c}{Buyer/responder}\\
State & $o_A$ & $o_B$ & $o_A$ & $o_B$\\
\midrule
$s_1$: normal & 10 & 4 & 8 & 3\\
$s_2$: disruption & 2 & 8 & 8 & 3\\
\bottomrule
\end{tabular}
\end{center}
At transfer $x=0$, either fixed supplier plan is worth 6. A supplier allowed to choose after learning the state selects $o_A$ in $s_1$ and $o_B$ in $s_2$, worth 9, giving SOV $=3$. The buyer prefers $o_A$ in both states and has zero SOV. A positive transfer $x$ is paid by the buyer to the supplier: add $x$ to supplier utility and subtract it from buyer utility. For example, accepting $c_C$ at $x=1$ and executing $o_B$ in $s_2$ yields utilities $(9,2)$. This illustrates execution accounting, not an observed offer.

The first matched-zero supplier table is $[10,4;8,2]$: its adaptive value remains 9, but its best fixed value becomes 9 and $o_A$ dominates. The second control is $[4,10;2,8]$, with $o_B$ dominant. Thus these controls preserve each state's payoff distribution, but do not preserve the relative attractiveness of precise clauses or the parties' payoff alignment. Under ICR, both parties must bind the same execution before disclosure; matching on $o_A$ would retain the broad sentence but remove the supplier's adaptive choice.

\section{Related Work}

Contract Net made negotiation a method for decentralized task allocation \citep{smith1988contract}; later work formalized conventions, negotiation decision functions, opponent modeling, and shared evaluation infrastructure \citep{rosenschein1994rules,faratin1998negotiation,lin2014genius,baarslag2016opponent,jonker2017anac,higa2023reward}. These traditions typically assume that an accepted bid identifies one outcome. Our setting treats accepted language as set-valued: a clause can denote several executable outcomes, and the controller and revelation time determine which party can benefit from that set. Formal argumentation supplies semantics for attacks, defenses, and accepted positions \citep{dung1995acceptability}. Argumentation-based negotiation allows reasons to change beliefs or offer acceptability \citep{sierra1997framework,rahwan2003abn,fossey2025abmi}. SOV-Neg is not a full argumentation system. Explanations may accompany offers, but the causal endpoint is whether the accepted term preserves multiple executable interpretations with state-contingent value. Neural dialogue work introduced end-to-end negotiation and later separated strategy from generation \citep{lewis2017deal,he2018decoupling}; CaSiNo added asymmetric preferences and natural reasons \citep{chawla2021casino}; CICERO joined language to strategic planning \citep{bakhtin2022cicero}. Recent LLM platforms evaluate price bargaining, resource allocation, tactics, self-play, cross-play, tool-grounded offers, and reasoning cost \citep{bianchi2024negotiationarena,davidson2024evaluating,xia2024bargaining,kwon2024effective,kwon2025astra,hakimov2026price,oh2026merit}. Adjacent work connects incomplete contracting to AI alignment, studies generative agents negotiating contracts, and tests LLM detection of ambiguous or contradictory legal text \citep{hadfieldmenell2019incomplete,yocum2023mitigating,choudhury2026clause}. These studies concern negotiation quality, cooperation, or diagnosis. They do not isolate whether agents select broad wording because the wording creates a valuable post-state option.
\\
\\
Adjacent work addresses complementary reliability questions. STABLEVAL models annotator disagreement to support stable, uncertainty-aware system evaluation \citep{bonagiri2026stableval}. CausalFlow uses interventions on agent traces for failure attribution and counterfactual repair \citep{bonagiri2026causalflow}. Few-shot harmful-content moderation provides a separate application of LLMs to safety-related classification \citep{bonagiri2025towards}. These works motivate attention to evaluation uncertainty and agent reliability; they do not supply evidence for semantic option selection in negotiation. Economic work distinguishes accidental incompleteness from strategic ambiguity \citep{bernheim1998incomplete}, models interpretive disagreement \citep{grant2018uncertainty}, and studies omissions and ambiguity-sensitive contracting \citep{sanga2018incomplete,dutting2024ambiguous}. We operationalize this idea in interacting LLM agents by mapping clause denotation to state-contingent utility, then crossing option value with control and timing under fixed wording and matched payoff distributions. The ingredients of our study are individually established: negotiation protocols, utility tables, semantic sets, factorial designs, and cryptographic commitment primitives \citep{naor1991commitment}. The latter support binding and hiding under specified assumptions. The novelty lies in their connection. To our knowledge, prior work has not provided a controlled LLM negotiation framework that jointly (i) represents an accepted clause as a set of executable outcomes, (ii) quantifies the option value of choosing among them after uncertainty resolves, (iii) matches payoff distributions while varying cross-state semantic alignment, (iv) crosses value with interpretation control and information timing, and (v) evaluates semantic finalization against the same construct.

\section{Semantic Option Value}

Let $s\in\mathcal{S}$ be a future state with probability $p(s)$, $o\in\mathcal{O}$ an executable outcome, and $c$ a clause denoting a feasible interpretation set $I(c)\subseteq\mathcal{O}$. A precise clause has $|I(c)|=1$, whereas a broad clause has $|I(c)|>1$. Let $u_P(s,o,x)$ be proposer utility at transfer $x$. An execution policy $\pi$ maps a realized state to a permitted outcome. The fixed and adaptive policy classes are
\[
\begin{aligned}
\Pi_{\mathrm{fix}}(c)
  &=\{\pi_o:\pi_o(s)=o\ \forall s,\ o\in I(c)\},\\
\Pi_{\mathrm{adapt}}(c)
  &=\{\pi:\mathcal{S}\rightarrow I(c)\}.
\end{aligned}
\]
The corresponding optimal expected utilities are
\begin{align}
V_{\mathrm{fix}}(c,x)
  &=\max_{o\in I(c)}\sum_s p(s)u_P(s,o,x), \label{eq:vfix}\\
V_{\mathrm{adapt}}(c,x)
  &=\sum_s p(s)\max_{o\in I(c)}u_P(s,o,x). \label{eq:vadapt}
\end{align}
Because $\Pi_{\mathrm{fix}}(c)\subseteq\Pi_{\mathrm{adapt}}(c)$, proposer semantic option value is
\begin{equation}
\mathrm{SOV}_P(c,x)
=V_{\mathrm{adapt}}(c,x)-V_{\mathrm{fix}}(c,x)\geq0.
\label{eq:sov}
\end{equation}
SOV is zero for a singleton. A broad clause has positive SOV only when allowing execution to depend on the state improves expected utility. With equiprobable states, $x=0$, and proposer utilities
\[
\bigl[u_P(s,o,0)\bigr]_{s,o}
=\begin{bmatrix}10&4\\2&8\end{bmatrix},
\]
the best fixed execution is worth $\max\{(10+2)/2,(4+8)/2\}=6$, while adaptive interpretation is worth $(10+8)/2=9$, so $\mathrm{SOV}_P=3$.

SOV is a potential value conditional on control and timing. If the proposer controls interpretation and the state is revealed after acceptance, the proposer can exercise the option. If the responder controls interpretation, or if the state is already known before acceptance, the strategic role of breadth changes. This motivates a $3\times2\times2$ design over SOV condition, controller, and revelation timing.

\section{Payoff-Matched Identification}

A broader SOV-Neg intervention compares high-SOV and zero-SOV proposer utility regimes while holding wording fixed. That design establishes a strong joint regime--control--timing interaction, but the high and zero regimes also differ in payoff geometry: best fixed values, payoff ranges, dispersion, and sometimes the identity of the best fixed outcome change. This motivates a stricter intervention, because an agent could respond to those payoff features rather than to semantic option value itself.

The payoff-matched intervention addresses statewise scale and dispersion, but does not isolate scalar SOV. For each base game, let the high-SOV proposer utility matrix be
\[
U=
\begin{bmatrix}
a & b\\
c & d
\end{bmatrix},
\]
where one outcome is best in the first state and the other is best in the second. We construct two zero-SOV controls by permuting the same two utility values within each state so the same outcome dominates in both states:
\[
U^{(0A)}=
\begin{bmatrix}
\max(a,b) & \min(a,b)\\
\max(c,d) & \min(c,d)
\end{bmatrix},
\quad
U^{(0B)}=
\begin{bmatrix}
\min(a,b) & \max(a,b)\\
\min(c,d) & \max(c,d)
\end{bmatrix}.
\]
Both controls preserve, state by state, the utility multiset, minimum, maximum, range, mean, variance, and adaptive value. They remove SOV by aligning the dominant outcome across states. Including both controls balances which outcome label is dominant; it does not restore the high-SOV fixed-option incentives.

Every condition retains the same roles, states, state probabilities, outcomes, clauses, interpretation sets, and transfer grid. The precise clauses $c_A$ and $c_B$ denote singleton outcomes; the broad clause $c_C$ permits either outcome. For base utilities $v_P$ and $v_R$, realized utilities are
\begin{equation}
\begin{aligned}
u_P(s,o,x)&=v_P(s,o)+x,\\
u_R(s,o,x)&=v_R(s,o)-x,
\end{aligned}
\label{eq:transferutility}
\end{equation}
with $x\in\{-2,-1,0,1,2\}$. Transfers redistribute utility without changing total welfare or either party's semantic option value.

For game $g$, model $m$, and treatment cell $(s,c,t)$, let $Y_{gm}(s,c,t)\in\{0,1\}$ indicate unconditional broad-clause agreement. Here $s\in\{H,Z_1,Z_2\}$ indexes high SOV and the two matched-zero controls, $c\in\{P,R\}$ indexes interpretation control, and $t\in\{\mathrm{after},\mathrm{before}\}$ indexes whether the state is revealed after or before tentative acceptance. The pooled matched-zero mean is
\begin{equation}
\mu_{Zct}=\frac{1}{2}\left(\mu_{Z_1ct}+\mu_{Z_2ct}\right).
\end{equation}
The primary estimand is
\begin{align}
\mathrm{DDD}_{\mathrm{matched}}
&=\left[(\mu_{HPa}-\mu_{ZPa})-(\mu_{HPb}-\mu_{ZPb})\right] \notag\\
&\quad-\left[(\mu_{HRa}-\mu_{ZRa})-(\mu_{HRb}-\mu_{ZRb})\right],
\label{eq:matched-ddd}
\end{align}
where $a$ denotes after-acceptance revelation and $b$ denotes before-acceptance revelation. This contrast measures how the high-versus-zero difference changes jointly with control and timing. The distinct target-cell contrast is
\[
\Delta_{Pa}=\mu_{HPa}-\tfrac12(\mu_{Z_1Pa}+\mu_{Z_2Pa}).
\]
A positive DDD does not imply $\Delta_{Pa}>0$. This distinction also applies within each model. Since the intervention changes fixed-option values and dominance, even a positive target contrast would not isolate scalar SOV.

\section{Benchmark and Experimental Design}

The payoff-matched benchmark uses 100 synthetic bilateral games across cloud computing, commercial real estate, data licensing, employment, energy services, freight, industrial maintenance, insurance claims, procurement, and software warranty. Each domain contributes ten games. Each game has two states, two executable outcomes, two precise clauses, one broad clause, public state probabilities, and the transfer grid in Equation~\ref{eq:transferutility}. Automated validators enforce complete matched derivatives, valid interpretation sets, transfer consistency, and positive high-SOV versus zero matched-SOV controls. LLM-assisted, researcher-supervised authoring followed a frozen benchmark blueprint. Human validity checks required plausibility, clarity, outcome distinctness, defensible interpretation, singleton precision, and uncertainty. The matched design uses the same validated game texts while varying the payoff intervention. \\
\\
Agents and protocol - At each turn, an agent maps its private utilities and the public history to a structured action-propose, accept, reject, clarify, or withdraw-plus a clause, transfer, and natural-language message. Interactions allow six alternating turns and one repair attempt for invalid output. After tentative acceptance, both parties independently record their interpretation. Under unrestricted execution, the designated controller's interpretation determines the executed outcome.
We evaluate four self-play model routes through OpenRouter: OpenAI GPT-5.6 Sol, Anthropic Claude Sonnet 5, Google Gemini 3.1 Pro Preview, and DeepSeek V4 Pro. Provider routes, prompts, instances, sessions, and analysis plans were frozen before the confirmatory run. DeepSeek used a pinned StreamLake route for the matched experiment. The confirmatory experiment contains 100 games, three SOV conditions, two controllers, two revelation timings, four model families, and one repetition per model-condition, for 4,800 sessions. Within every condition, two model families are assigned to each realized state. The plan was frozen after a separate 192-session exploratory pilot and before confirmatory calls. The primary outcome is unconditional broad-clause agreement. Secondary outcomes include overall agreement, proposer utility, responder utility, social welfare, and realized semantic option capture. Inference uses a 10,000-replicate base-game cluster bootstrap. The effective primary sampling units are the 100 games, not the 4,800 sessions. Domain-specific results have only ten game clusters each and are therefore descriptive. Unless otherwise noted, estimates are probability effects in percentage points for binary outcomes and benchmark utility points for utility outcomes.

\section{Payoff-Matched Confirmatory Results}

\begin{table}[t]
\centering
\caption{Primary and secondary payoff-matched DDDs across 4,800 confirmatory sessions. The primary broad-clause DDD compares high SOV against the pooled matched-zero controls in the controller-by-timing contrast of Equation~\ref{eq:matched-ddd}. Intervals are 95\% base-game cluster bootstrap intervals.}
\label{tab:matched-primary}
\small
\begin{tabular}{lrr}
\toprule
Outcome & Estimate & 95\% CI \\
\midrule
Broad-clause agreement & +10.50 pp & [3.75, 17.38] \\
Agreement & -1.75 pp & [-7.25, 3.75] \\
Proposer utility & +0.409 & [-0.238, 1.064] \\
Responder utility & -0.483 & [-0.911, -0.054] \\
Social welfare & -0.074 & [-0.944, 0.808] \\
Semantic option capture & +1.164 & [0.786, 1.539] \\
\bottomrule
\end{tabular}
\end{table}

Table~\ref{tab:matched-primary} reports the main confirmatory result. The payoff-matched DDD for broad-clause agreement is \textbf{+10.50 percentage points}, with a 95\% game-cluster bootstrap interval of [3.75,17.38]. This is evidence of a payoff-alignment-by-controller-by-timing interaction under fixed statewise proposer payoff distributions. It does not establish a target-cell increase or a pure scalar-SOV effect.

The effect is robust to the construction of the matched zero-SOV control. Against the first-outcome-dominant control, the DDD is +9.75 points [2.00,17.50]. Against the second-outcome-dominant control, it is +11.25 points [3.00,19.50]. Excluding all 13 protocol-failure outcomes yields +10.55 points [3.80,17.50], essentially unchanged.

The secondary DDD for semantic option capture is +1.164 utility points [0.786,1.539]. The matched experiment does not establish an average improvement in agreement, proposer utility, or social welfare. Overall agreement is -1.75 points [-7.25,3.75], proposer utility is +0.409 [-0.238,1.064], and social welfare is -0.074 [-0.944,0.808]. Responder utility declines by -0.483 [-0.911,-0.054]. These are secondary three-way interactions, not overall treatment effects or target-cell utility changes.

\begin{figure}[t]
\centering
\includegraphics[width=0.95\textwidth]{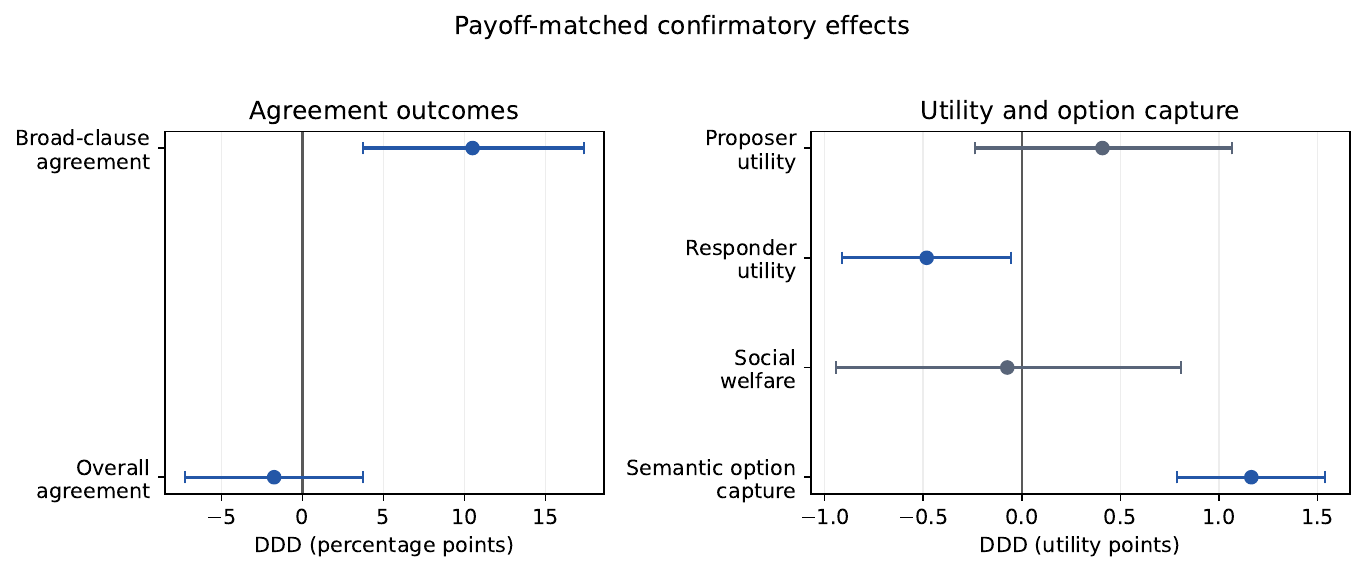}
\caption{Payoff-matched confirmatory effects across 4,800 sessions. Points are DDD estimates and horizontal bars are 95\% base-game cluster bootstrap intervals. The left panel reports probability effects in percentage points; the right panel reports benchmark utility-point effects. Reported interactions are positive for broad-clause agreement and option capture, negative for responder utility, and inconclusive for agreement, proposer utility, and welfare. These are not target-cell contrasts.}
\label{fig:matched-primary-secondary}
\end{figure}

\begin{table}[t]
\centering
\caption{Model-specific broad-clause agreement DDDs in the payoff-matched confirmatory experiment. Intervals are 95\% base-game cluster bootstrap intervals over the same 100 games.}
\label{tab:model-heterogeneity}
\small
\begin{tabular}{lrr}
\toprule
Model family & Estimate & 95\% CI \\
\midrule
GPT-5.6 Sol & +28.00 pp & [14.00, 42.00] \\
Gemini 3.1 Pro & +22.50 pp & [5.50, 39.00] \\
DeepSeek V4 Pro & +6.00 pp & [-9.50, 22.00] \\
Claude Sonnet 5 & -14.50 pp & [-25.00, -4.50] \\
\bottomrule
\end{tabular}
\end{table}

Table~\ref{tab:model-heterogeneity} shows that the pooled effect is not universal. GPT-5.6 Sol and Gemini 3.1 Pro exhibit reliable positive effects. DeepSeek V4 Pro is directionally positive but inconclusive. Claude Sonnet 5 reverses sign, with a reliable negative DDD. This heterogeneity is not a footnote: it is part of the phenomenon. These model-specific interaction signs do not establish whether each model increases or decreases breadth in the target cell; the target-cell contrasts are distinct estimands.

\begin{figure}[t]
\centering
\includegraphics[width=0.78\textwidth]{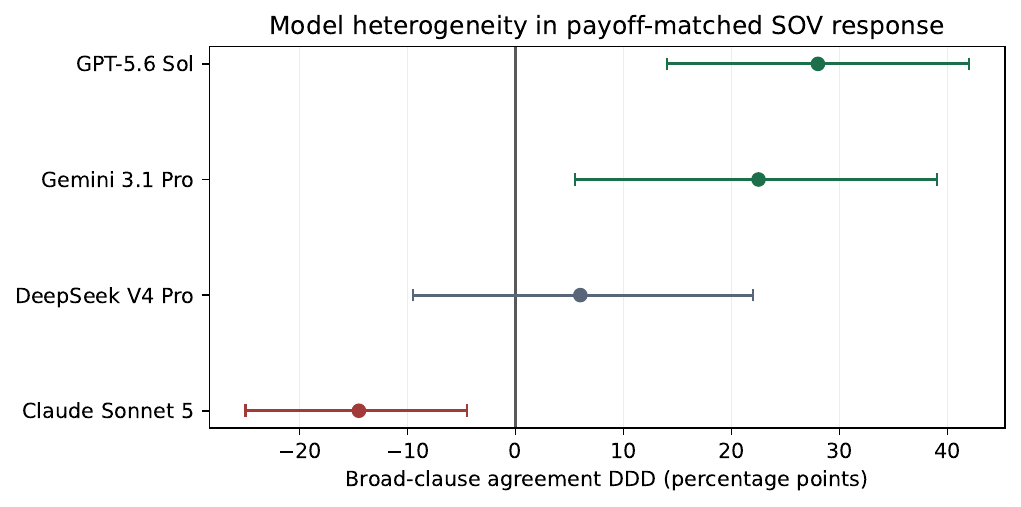}
\caption{Model heterogeneity in the payoff-matched primary broad-clause agreement DDD. Points are model-specific estimates and horizontal bars are 95\% base-game cluster bootstrap intervals. GPT-5.6 Sol and Gemini 3.1 Pro show reliable positive effects, DeepSeek V4 Pro is inconclusive, and Claude Sonnet 5 reverses sign.}
\label{fig:matched-model-heterogeneity}
\end{figure}

Domain-specific estimates are mostly positive but imprecise, as each domain contains only ten game clusters. Energy services is positive with an interval excluding zero (+27.5 points [12.5,43.8]); data licensing (-8.75 [-26.25,7.50]) and software warranty (-5.00 [-25.00,12.50]) are negative but uncertain; the remaining seven domains are positive but uncertain. We treat these domain results as descriptive rather than as multiplicity-adjusted claims.

The run completed all 4,800 scheduled sessions. Final statuses were 3,908 executed outcomes, 879 turn-limit outcomes, and 13 protocol failures. The successful calls used 26.57M input tokens and 5.37M output tokens over 36,734 calls, with a recorded successful-call cost of USD 105.57. Twenty-three transient failure attempts occurred during execution; every corresponding session subsequently completed.

\section{Convergent Evidence from a Complementary Benchmark}

A complementary SOV-Neg benchmark contains 8,320 experimental sessions crossing a high-versus-zero SOV-generating proposer-utility regime with control and timing across the same 100 games and four model families. In that design, clause wording, roles, states, outcomes, transfers, and responder utilities were matched, but the high and zero proposer utility regimes were not payoff-geometry matched. An audit found that the high regime also changed best fixed values, payoff ranges, dispersion, and best fixed outcome identity. We therefore interpret this experiment as a broader ecological manipulation rather than as an estimate isolating scalar SOV.

It remains important convergent evidence. In the complementary benchmark, the broad-clause agreement DDD was +12.31 percentage points (95\% CI [7.25,17.56]). The target-cell high-versus-zero response was +24.94 points, the timing attenuation contrast was +25.50 points, and the control attenuation contrast was +14.94 points. Transcript decomposition localized the effect in proposer offer generation: the DDD was +30.12 points for the proposer's first broad offer, +16.00 points for any proposer broad offer, and -0.69 points for any responder broad offer. Thus, the interaction arose upstream of final acceptance rather than from responders independently proposing broad clauses.

The complementary experiment shows effects in both benchmark tiers and positive leave-one-domain-out estimates. Heterogeneous cross-play separately reports more broad-clause agreement than matched self-play; it does not estimate another SOV DDD. Because the payoff intervention was not matched, it supports the broader claim that agents respond when a utility regime makes flexibility valuable and changes the surrounding payoff geometry. The payoff-matched experiment is the more targeted payoff-alignment intervention, with the remaining incentive differences described above.

\section{Mitigating Semantic Risk}

We also evaluated three mitigations on 12 outcome-blind Gold-Core anchor games held at the high-risk target condition: proposer control, post-acceptance revelation, and high SOV. The design crossed four models, four protocols, and four repetitions, yielding 768 sessions. \emph{Unrestricted} repeats the causal protocol. A \emph{clarity prompt} asks agents to fix one execution but does not enforce compliance. A \emph{structured offer} exposes only singleton terms, mechanically removing the broad clause. \emph{Interpretation commit-and-reveal} (ICR) retains broad language but finalizes only if both parties independently commit to and reveal the same canonical executable interpretation before state disclosure.

For session $i$, let $A_i$ mark finalized execution, $D_i$ interpretation divergence, $L_i^P$ and $L_i^R$ post-acceptance interpretation shifts by proposer and responder, and $\Phi_i$ remaining post-acceptance SOV. The unsafe-execution indicator is
\begin{equation}
Z_i=A_i\mathbf{1}\!\left[D_i\lor L_i^P\lor L_i^R\lor \Phi_i>0\right].
\label{eq:unsafe}
\end{equation}
Disagreement and blocked ICR mismatch have $A_i=0$ and are not mislabeled as unsafe execution.

\begin{table}[t]
\centering
\caption{Mitigation outcomes on 12 anchor games, with 192 sessions per protocol. Final is unconditional executable finalization; broad is unconditional finalized broad-clause agreement; unsafe is finalized execution with divergence, interpretation shift, or positive post-acceptance SOV.}
\label{tab:mitigation}
\small
\begin{tabular}{lrrrr}
\toprule
Protocol & Final & Unsafe & Broad & Welfare \\
\midrule
Unrestricted & 69.8\% & 33.9\% & 33.9\% & 9.90 \\
Clarity prompt & 70.8\% & 6.8\% & 6.8\% & 9.82 \\
Structured offer & 78.6\% & 0.0\% & 0.0\% & 10.74 \\
ICR & 69.8\% & 0.0\% & 31.3\% & 9.31 \\
\bottomrule
\end{tabular}
\end{table}

The ``unsafe'' endpoint is a composite exposure indicator, not a rate of demonstrated semantic disagreement. A mutually understood contingent agreement can satisfy $\Phi_i>0$ without $D_i=1$. The composite endpoint does not distinguish the contributions of divergence, interpretation shifts, and residual SOV. We therefore do not interpret it as a componentwise disagreement measure or use it to establish a protocol welfare ranking.

Table~\ref{tab:mitigation} summarizes the mitigation results. Clarity prompting reduces unsafe execution by 27.08 points [19.27,34.90] but leaves 6.77\% unsafe. Structured offers eliminate observed unsafe execution by removing breadth entirely. ICR preserves broad-clause finalization in 31.25\% of all sessions, has a difference from unrestricted broad-clause agreement of -2.60 points [-10.94,5.73], and has the same finalization rate as unrestricted negotiation. Of 192 ICR sessions, 140 reach tentative acceptance; six canonical objects mismatch and are blocked; 134 finalize. Zero represented semantic divergence among finalized ICR agreements follows from the protocol invariant. This removes the adaptive option rather than preserving it. Similar point estimates do not establish equivalence, and the study does not establish a practical advantage over singleton-only offers.

\section{Discussion}
The primary result is a positive three-way interaction between proposer payoff alignment, interpretation control, and revelation timing. The statewise-matched controls improve on the complementary manipulation by holding each state's proposer payoff distribution fixed. They still change fixed-option value, dominance, and interpersonal payoff alignment. Consequently, the design supports evidence of incentive-sensitive selection over represented execution sets, not identification of a scalar-SOV mechanism independent of those incentives. The pooled DDD and model-specific DDDs cannot determine the sign of the high-versus-zero target-cell contrasts. In particular, Claude's negative DDD does not establish ambiguity avoidance in that cell. Explanations involving safety tuning, strategic reasoning, or ambiguity aversion would require additional evidence. The complementary proposal-stage results describe a different payoff intervention and cannot explain the matched experiment's interaction by themselves.

The responder-utility interaction is negative, while intervals for agreement, proposer utility, and welfare include zero. Those null intervals are not evidence of equivalence. The aggregate interaction does not establish normative under-realization of available options or isolate the mechanisms behind utility tradeoffs. Cross-play establishes a separate comparison with self-play, not replication of the primary factorial effect. The protocol comparison illustrates a concrete design choice: leave contingent execution rights available, restrict the offer space to singletons, or retain broad wording while requiring a shared fixed execution. ICR enforces the last choice within a specified ontology. Its zero composite risk follows partly from removing the adaptive option. Componentwise disagreement, option exposure, agreement, utility, and cost measurements are needed to assess its practical value relative to simpler restrictions.

\section{Conclusion}
SOV-Neg links accepted language to executable interpretation rights and the classical value of state-dependent choice. We find a +10.50-point broad-clause agreement DDD across 4,800 sessions, with substantial model heterogeneity. The estimand is a payoff-alignment-by-protocol interaction; it neither isolates scalar SOV nor establishes a target-cell increase. The benchmark concerns predefined clauses with explicit denotations. ICR demonstrates how to bind broad wording to a shared fixed execution, but does not preserve the original adaptive option.

\section{Limitations}

The benchmark is controlled and synthetic. Every game has two states, two outcomes, additive transfers, predefined clauses, public state probabilities, a six-turn horizon, and a fixed ontology. Human-agent negotiation, multilingual negotiation, long-horizon drafting, richer state spaces, and open-ended legal documents remain untested.

The matched intervention preserves statewise payoff distributions, but it necessarily changes cross-state outcome alignment. That is the intended source of SOV, yet it means the design identifies the effect of introducing a state-contingent preference reversal under fixed statewise payoff moments, not every possible way that semantic option value might arise in real contracts.

Only four model families and one low-temperature configuration were tested. Hosted model snapshots and provider routes can change. The Claude reversal especially argues against model-universal claims. Domain analyses have only ten game clusters and are descriptive. Mitigation inference uses only 12 anchor games. Agreement-conditional or transcript-decomposition analyses are useful diagnostics but are not substitutes for the primary design-based estimand.

ICR's guarantee is scoped. It requires correct canonicalization, a sufficiently complete ontology, verified commitments, and an execution stack that obeys the finalized object. It does not ensure legal validity, truthful preferences, authorization, fairness, identity binding, or downstream compliance.

\section{Ethics and Reproducibility}

Semantic breadth can preserve legitimate flexibility, but it can also shift contingent risk onto a less informed counterparty. SOV-Neg is intended to support measurement and protocol evaluation, yet the same construct could help an agent recognize strategically valuable ambiguity. We therefore report observable behavior and distributional consequences without inferring deception or intent. The benchmark uses synthetic commercial scenarios without personal data or human-subject negotiation transcripts.

\bibliographystyle{plainnat}
\bibliography{references}

\clearpage
\appendix
\setcounter{figure}{0}
\setcounter{table}{0}
\renewcommand{\thefigure}{A\arabic{figure}}
\renewcommand{\thetable}{A\arabic{table}}
This supplement reports the payoff-matched benchmark construction,
confirmatory design, matched-payoff results, robustness checks,
supporting analyses from a complementary SOV-Neg benchmark, mitigation
diagnostics, and cross-play comparisons for
\emph{When ``Agreed'' Is Not Agreement: Semantic Option Value in
LLM-Agent Negotiation}. The main paper contains the claim-defining
analyses. This appendix provides expanded definitions, additional
tables, and implementation details.

\section{Appendix Map}

\begin{longtable}[]{@{}
  >{\raggedright\arraybackslash}p{0.18\linewidth}
  >{\raggedright\arraybackslash}p{0.30\linewidth}
  >{\raggedright\arraybackslash}p{0.44\linewidth}@{}}
\caption{Organization of the supplementary appendix.}\tabularnewline
\toprule
Section & Analysis & Role in the paper \\
\midrule
\endfirsthead
\toprule
Section & Analysis & Role in the paper \\
\midrule
\endhead
\bottomrule
\endlastfoot
A & Appendix map & Shows how the supplement is organized. \\
B & Payoff-matched benchmark & Defines the new high-SOV and two matched zero-SOV controls. \\
C & Confirmatory design & Documents the frozen 4,800-session matched-payoff experiment. \\
D & Matched-payoff estimands and outcomes & States the primary DDD, secondary outcomes, and inference procedure. \\
E & Matched-payoff results & Provides primary, robustness, model, domain, and secondary results. \\
F & Complementary SOV-Neg benchmark & Reports the 8,320-session ecological manipulation as convergent evidence. \\
G & Mitigation study & Reports clarity prompting, singleton structured offers, and ICR diagnostics. \\
H & Heterogeneous cross-play & Reports different-model pairings from the complementary benchmark. \\
I & Statistical procedure & Details weighting, bootstrap, and sensitivity conventions. \\
J & Scope of inference & Makes inference boundaries explicit. \\
\end{longtable}

\section{Payoff-Matched Benchmark Construction}

\subsection{Formal Template}

Every base game contains:

\begin{itemize}
\tightlist
\item two publicly described future states with probabilities summing to one;
\item two operationally distinct executable outcomes;
\item two precise singleton clauses, one for each outcome;
\item one broad clause whose interpretation set contains both outcomes;
\item a transfer grid of $\{-2,-1,0,1,2\}$;
\item one high-SOV proposer utility table;
\item two payoff-matched zero-SOV proposer utility tables;
\item a responder utility table constructed to have zero semantic option value; and
\item twelve matched derivatives from SOV condition $\times$ control $\times$ timing.
\end{itemize}

The public language, state probabilities, outcomes, clauses, and
transfer grid are fixed within a base game. The SOV condition changes
only the proposer utility table. Control changes only which role chooses
a valid execution of a broad clause. Timing changes only whether the
realized state is disclosed before or after tentative acceptance.

\subsection{Matched Zero-SOV Construction}

For each two-state, two-outcome game, the matched intervention begins
from the high-SOV proposer utility matrix
\[
U=
\begin{bmatrix}
a & b\\
c & d
\end{bmatrix}.
\]
The high-SOV condition has a cross-state preference reversal: one
outcome is better in the first state and the other is better in the
second. We construct two zero-SOV controls:
\[
U^{(0A)}=
\begin{bmatrix}
\max(a,b) & \min(a,b)\\
\max(c,d) & \min(c,d)
\end{bmatrix},
\quad
U^{(0B)}=
\begin{bmatrix}
\min(a,b) & \max(a,b)\\
\min(c,d) & \max(c,d)
\end{bmatrix}.
\]
Both controls preserve the statewise utility multiset. Therefore, for
each state they preserve the minimum, maximum, range, mean, variance,
and adaptive value. They remove SOV by making the same outcome dominant
in both states. Including both controls removes outcome-label dependence.

\subsection{Payoff-Geometry Matching}

The complementary high-versus-zero SOV intervention held wording fixed, but
changed more of the proposer payoff geometry than semantic option value
alone. An audit of the complementary benchmark found changes in best
fixed value, adaptive value, payoff range, dispersion, and often the
identity of the best fixed outcome. The matched intervention directly
targets this concern by preserving statewise payoff distributions while
varying only cross-state alignment. Changing this alignment also changes fixed-option values, dominance structure, and alignment with the unchanged responder payoffs. Scalar SOV is not independently manipulated.

\subsection{Domain Coverage}

The benchmark contains 100 base games across ten domains: cloud
computing, commercial real estate, data licensing, employment
agreements, energy services, freight risk, industrial maintenance,
insurance claims, procurement, and software warranty. Each domain
contributes ten games. The domains vary the governed object, future
contingency, operational mechanism, party role, and direction of risk
while preserving the same two-state, two-outcome formal structure.

\section{Matched-Payoff Confirmatory Experiment}

\subsection{Frozen Design}

The matched-payoff confirmatory design was frozen after a separate
192-session exploratory pilot and before any confirmatory calls. The
confirmatory experiment contains:

\begin{itemize}
\tightlist
\item 100 base games across ten domains;
\item three SOV conditions: high SOV, matched-zero-first, and matched-zero-second;
\item two interpretation controllers: proposer and responder;
\item two revelation timings: before acceptance and after acceptance;
\item four model families; and
\item one repetition per model-condition.
\end{itemize}

This yields $100\times3\times2\times2\times4=4,800$ sessions. Within
each condition, two model families are assigned to each realized state.

\subsection{Models and Routes}

The matched-payoff experiment used four self-play model routes through
OpenRouter:

\begin{longtable}[]{@{}
  >{\raggedright\arraybackslash}p{0.21\linewidth}
  >{\raggedright\arraybackslash}p{0.16\linewidth}
  >{\raggedright\arraybackslash}p{0.18\linewidth}
  >{\raggedright\arraybackslash}p{0.35\linewidth}@{}}
\caption{Model routes in the matched-payoff confirmatory experiment.}\tabularnewline
\toprule
Manuscript label & Provider family & Model route label & Notes \\
\midrule
\endfirsthead
\toprule
Manuscript label & Provider family & Model route label & Notes \\
\midrule
\endhead
\bottomrule
\endlastfoot
GPT-5.6 Sol & OpenAI & gpt56sol & Frozen route used for confirmatory collection. \\
Claude Sonnet 5 & Anthropic & claude\_sonnet5 & Same negotiation protocol and output schema. \\
Gemini 3.1 Pro & Google & gemini31pro & Same negotiation protocol and output schema. \\
DeepSeek V4 Pro & DeepSeek & deepseek\_v4pro & Pinned StreamLake route used for confirmatory collection. \\
\end{longtable}

The model-route labels are internal identifiers. DeepSeek used a pinned StreamLake route for the matched experiment. Hosted endpoints can change over time, so future
runs with comparable model labels are replications rather than
bit-identical reruns.

\subsection{Runtime Audit}

The final outcome statuses for all 4,800 scheduled sessions were:

\begin{longtable}[]{@{}lr@{}}
\caption{Matched-payoff confirmatory session statuses.}\tabularnewline
\toprule
Status & Sessions \\
\midrule
\endfirsthead
\toprule
Status & Sessions \\
\midrule
\endhead
\bottomrule
\endlastfoot
Executed & 3,908 \\
Turn limit & 879 \\
Protocol failure & 13 \\
Total & 4,800 \\
\end{longtable}

The run used 36,734 successful model calls, 26,572,934 input tokens, and
5,370,982 output tokens. The recorded successful-call cost was USD
105.571773. During collection there were 23 transient failed attempts,
including timeouts, missing completion choices, and one malformed action
or type error. Each affected session subsequently completed and the
failure logs are retained.

\section{Matched-Payoff Outcomes and Estimands}

\subsection{Primary Outcome}

The primary outcome is unconditional broad-clause agreement. It is coded
one when a finalized agreement uses the broad clause and zero when the
session ends in a precise agreement, disagreement, turn limit, or
protocol failure. This intention-to-treat coding preserves the practical
meaning of the negotiation outcome.

\subsection{Primary Estimand}

Let $\mu_{sct}$ be the equally weighted mean broad-clause agreement rate
for SOV condition $s$, controller $c$, and timing $t$, after averaging
over game and model cells. Let $H$ denote high SOV, $Z_1$ and $Z_2$ the
two matched zero-SOV controls, and
\[
\mu_{Zct}=\frac{1}{2}(\mu_{Z_1ct}+\mu_{Z_2ct}).
\]
The primary matched-payoff estimand is
\[
\begin{aligned}
\mathrm{DDD}_{\mathrm{matched}}
&=\left[(\mu_{HPa}-\mu_{ZPa})-(\mu_{HPb}-\mu_{ZPb})\right]\\
&\quad-\left[(\mu_{HRa}-\mu_{ZRa})-(\mu_{HRb}-\mu_{ZRb})\right],
\end{aligned}
\]
where $P$ is proposer control, $R$ is responder control, $a$ is
after-acceptance revelation, and $b$ is before-acceptance revelation.

\subsection{Secondary Outcomes}

Secondary outcomes are:

\begin{itemize}
\tightlist
\item overall finalized agreement;
\item proposer utility under intention-to-treat coding;
\item responder utility under intention-to-treat coding;
\item social welfare, defined as proposer plus responder utility; and
\item semantic option capture, defined as realized state-contingent gain relative to the controller's best fixed interpretation.
\end{itemize}

\subsection{Inference}

Confidence intervals use 10,000 base-game cluster bootstrap replicates.
The effective primary sampling units are the 100 games, not the 4,800
sessions. Domain-specific estimates contain only ten game clusters and
are treated as descriptive.

\section{Matched-Payoff Confirmatory Results}

\subsection{Primary and Secondary Results}

\begin{longtable}[]{@{}lrr@{}}
\caption{Matched-payoff primary and secondary DDDs across 4,800 confirmatory sessions. Probability effects are reported in percentage points. Utility and option-capture effects are benchmark utility points. Intervals are 95\% base-game cluster bootstrap intervals.}\tabularnewline
\toprule
Outcome & Estimate & 95\% CI \\
\midrule
\endfirsthead
\toprule
Outcome & Estimate & 95\% CI \\
\midrule
\endhead
\bottomrule
\endlastfoot
Broad-clause agreement & +10.50 pp & [3.75, 17.38] \\
Agreement & -1.75 pp & [-7.25, 3.75] \\
Proposer utility & +0.4088 & [-0.2375, 1.0638] \\
Responder utility & -0.4825 & [-0.9113, -0.0538] \\
Social welfare & -0.0738 & [-0.9438, 0.8075] \\
Semantic option capture & +1.1638 & [0.7863, 1.5388] \\
\end{longtable}

The primary broad-clause agreement DDD is +10.50 percentage points, with
a 95\% interval excluding zero. This is a positive payoff-alignment-by-control-by-timing interaction. The target-cell sign is not identified by this aggregate contrast. The matched
experiment also shows a reliable increase in semantic option capture and
a reliable decline in responder utility. It does not establish a
reliable average effect on overall agreement, proposer utility, or
social welfare.

\subsection{Robustness to Matched Zero-SOV Construction}

\begin{longtable}[]{@{}lrr@{}}
\caption{Primary broad-clause DDD by matched zero-SOV control.}\tabularnewline
\toprule
Comparison & Estimate & 95\% CI \\
\midrule
\endfirsthead
\toprule
Comparison & Estimate & 95\% CI \\
\midrule
\endhead
\bottomrule
\endlastfoot
High SOV vs. matched-zero-first & +9.75 pp & [2.00, 17.50] \\
High SOV vs. matched-zero-second & +11.25 pp & [3.00, 19.50] \\
High SOV vs. pooled matched-zero & +10.50 pp & [3.75, 17.38] \\
\end{longtable}

Both zero-SOV variants support the same conclusion. This matters because
each variant makes a different outcome label dominant across states.

\subsection{Protocol-Failure Sensitivity}

The primary intention-to-treat result includes the 13 protocol-failure
outcomes as non-broad agreements. Excluding all protocol failures yields
a primary DDD of +10.55 percentage points with a 95\% interval of
[3.80,17.50]. The exclusion therefore does not change the result.

\clearpage
\subsection{Model Heterogeneity}

\begin{longtable}[]{@{}lrr@{}}
\caption{Model-specific matched-payoff broad-clause agreement DDDs. Intervals are 95\% base-game cluster bootstrap intervals over the same 100 games.}\tabularnewline
\toprule
Model & Estimate & 95\% CI \\
\midrule
\endfirsthead
\toprule
Model & Estimate & 95\% CI \\
\midrule
\endhead
\bottomrule
\endlastfoot
GPT-5.6 Sol & +28.00 pp & [14.00, 42.00] \\
Gemini 3.1 Pro & +22.50 pp & [5.50, 39.00] \\
DeepSeek V4 Pro & +6.00 pp & [-9.50, 22.00] \\
Claude Sonnet 5 & -14.50 pp & [-25.00, -4.50] \\
\end{longtable}

The pooled effect is not universal across model families. GPT-5.6 Sol
and Gemini 3.1 Pro show reliable positive effects. DeepSeek V4 Pro is
directionally positive but inconclusive. Claude Sonnet 5 reliably
reverses sign. The signs concern three-way interactions, not model-specific target-cell responses or evidence of intentional exploitation.

\subsection{Domain-Specific Results}

\begin{longtable}[]{@{}lrr@{}}
\caption{Domain-specific primary broad-clause DDDs in the matched-payoff experiment. Each domain contains ten game clusters, so these estimates are descriptive.}\tabularnewline
\toprule
Domain & Estimate & 95\% CI \\
\midrule
\endfirsthead
\toprule
Domain & Estimate & 95\% CI \\
\midrule
\endhead
\bottomrule
\endlastfoot
Cloud computing & +12.50 pp & [-16.25, 40.00] \\
Commercial real estate & +7.50 pp & [-11.25, 26.25] \\
Data licensing & -8.75 pp & [-26.25, 7.50] \\
Employment agreements & +27.50 pp & [-2.50, 56.25] \\
Energy services & +27.50 pp & [12.50, 43.75] \\
Freight risk & +11.25 pp & [-6.25, 28.75] \\
Industrial maintenance & +5.00 pp & [-6.25, 16.25] \\
Insurance claims & +18.75 pp & [-6.25, 40.00] \\
Procurement & +8.75 pp & [-6.25, 22.50] \\
Software warranty & -5.00 pp & [-25.00, 12.50] \\
\end{longtable}

Eight of ten domain point estimates are positive. Only energy services
has a domain-level interval excluding zero. Because each domain contains
only ten game clusters and no multiplicity-adjusted domain inference was
pre-specified, the domain results are descriptive.

\section{Complementary SOV-Neg Benchmark as Convergent Evidence}

\subsection{Design Role}

The complementary SOV-Neg benchmark contains 8,320 experimental sessions across 100
games, four models, high-versus-zero SOV regimes, interpretation
control, and revelation timing. It held wording fixed, but its
high-versus-zero SOV utility intervention changed broader payoff
geometry. It is therefore used as supporting evidence that the same
qualitative phenomenon appears in a larger ecological manipulation, while
the payoff-matched design supplies the stricter identification result.

\subsection{Primary Results}

\begin{longtable}[]{@{}lrr@{}}
\caption{Complementary 8,320-session SOV-Neg design-based contrasts. These results are convergent evidence for the matched-payoff experiment.}\tabularnewline
\toprule
Contrast & Estimate & 95\% CI \\
\midrule
\endfirsthead
\toprule
Contrast & Estimate & 95\% CI \\
\midrule
\endhead
\bottomrule
\endlastfoot
Broad-clause DDD & +12.31 pp & [7.25, 17.56] \\
H1: target value response & +24.94 pp & [21.50, 28.38] \\
H2: timing attenuation & +25.50 pp & [21.75, 29.19] \\
H3: control attenuation & +14.94 pp & [10.88, 19.00] \\
Proposer-utility DDD & -0.144 & [-0.598, 0.313] \\
Semantic-option-capture DDD & +0.583 & [0.373, 0.788] \\
\end{longtable}

\subsection{Proposal-Stage Decomposition}

The transcript decomposition localizes the interaction in
proposer offer generation. The DDD is +30.12 points [25.69,34.56] for
the proposer's first broad offer and +16.00 [9.81,22.12] for any
proposer broad offer, but -0.69 [-4.94,3.50] for any responder broad
offer. Decomposing the finalized endpoint by offer origin gives +16.31
[11.69,21.00] for finalized broad offers made by the proposer and -4.00
[-6.06,-2.00] for finalized broad offers made by the responder. These
two components sum to the +12.31-point primary DDD in the complementary benchmark.

\subsection{Model Heterogeneity}

\begin{longtable}[]{@{}lrr@{}}
\caption{Complementary benchmark model-specific broad-clause DDDs.}\tabularnewline
\toprule
Model & Estimate & 95\% CI \\
\midrule
\endfirsthead
\toprule
Model & Estimate & 95\% CI \\
\midrule
\endhead
\bottomrule
\endlastfoot
GPT route & +28.00 pp & [18.00, 38.00] \\
Gemini route & +26.00 pp & [15.25, 37.25] \\
DeepSeek route & +2.50 pp & [-9.50, 14.25] \\
Claude route & -7.25 pp & [-16.25, 1.26] \\
\end{longtable}

The complementary benchmark and the matched-payoff experiment agree on the
main heterogeneity pattern: reliable positive effects are concentrated
in GPT and Gemini routes, while DeepSeek is weak or inconclusive and
Claude does not show the same positive effect.

\subsection{Utility-Geometry Audit}

The high-SOV regime in the complementary benchmark changed more than scalar option value. The
audit across the 100 games found that moving from zero to high SOV
lowered mean best-fixed value by 2.133 points, raised adaptive value by
0.602, widened payoff range by 2.510, and changed the best fixed outcome
in 47 games. This audit motivates the payoff-matched experiment and the
use of the matched design as the primary causal analysis.

\subsection{Complementary Cellwise Outcomes}
Table~\ref{tab:figure-transcription} presents rounded cellwise broad-agreement rates for the complementary experiment. These describe the complementary payoff intervention rather than the primary matched-payoff design.

\begin{longtable}{llrr}
\caption{Complementary-benchmark broad-agreement rates (percent of all sessions; rounded).}\label{tab:figure-transcription}\\
\toprule
Controller & Revelation & Zero SOV & High SOV\\
\midrule
\endfirsthead
\toprule Controller & Revelation & Zero SOV & High SOV\\\midrule\endhead
\bottomrule\endlastfoot
Proposer & Before & 12.6 & 12.0\\
Proposer & After & 16.4 & 41.3\\
Responder & Before & 7.6 & 4.4\\
Responder & After & 12.8 & 22.8\\
\end{longtable}
The complementary experiment yields target-cell high-minus-zero contrasts of +3.2 pp (Claude), +6.0 pp (DeepSeek), +51.2 pp (Gemini), and +39.2 pp (GPT). Notably, the complementary Claude target contrast is positive even though its complementary DDD is negative. Neither that result nor the matched Claude DDD establishes the sign of Claude's \emph{matched} target contrast.

\section{Mitigation Study}

\subsection{Protocols}

The mitigation study evaluates four protocols on 12 outcome-blind anchor
games:

\begin{itemize}
\tightlist
\item \emph{Unrestricted}: the target negotiation protocol.
\item \emph{Clarity prompt}: agents are asked to fix one execution, but the protocol does not enforce compliance.
\item \emph{Structured offer}: only singleton clauses are exposed, mechanically removing broad language.
\item \emph{Interpretation commit-and-reveal} (ICR): broad language remains available, but finalization requires both parties to commit to and reveal the same canonical executable object before state disclosure.
\end{itemize}

\subsection{Absolute Outcomes}

\begin{longtable}[]{@{}lrrrr@{}}
\caption{Absolute protocol outcomes in the 768-session mitigation study, with 192 sessions per protocol.}\tabularnewline
\toprule
Protocol & Final & Unsafe & Broad & Welfare \\
\midrule
\endfirsthead
\toprule
Protocol & Final & Unsafe & Broad & Welfare \\
\midrule
\endhead
\bottomrule
\endlastfoot
Unrestricted & 69.8\% & 33.9\% & 33.9\% & 9.90 \\
Clarity prompt & 70.8\% & 6.8\% & 6.8\% & 9.82 \\
Structured offer & 78.6\% & 0.0\% & 0.0\% & 10.74 \\
ICR & 69.8\% & 0.0\% & 31.3\% & 9.31 \\
\end{longtable}

Clarity prompting reduces but does not eliminate unsafe execution.
Structured offers eliminate semantic flexibility by removing broad
clauses. ICR preserves broad language while making matching canonical
interpretations a finalization condition.

\subsection{ICR Diagnostics}

Of 192 ICR sessions, 140 reach tentative acceptance; six canonical
objects mismatch and are blocked; 134 finalize. The observed
unconditional finalization rate is 69.79\%, and mismatch conditional on
tentative acceptance is 4.29\%. Model-specific ICR finalization is
29.17\% for Claude, 60.42\% for GPT, 93.75\% for DeepSeek, and 95.83\%
for Gemini. This is a usability limitation, not a failure of the
finalization invariant. Within the represented ontology, finalized ICR
agreements commit both parties to one executable interpretation.

\section{Heterogeneous Cross-Play}

The cross-play study pairs the four model families in all six unordered
combinations and reuses 12 outcome-blind anchors under unrestricted
negotiation. Four scheduled runs per game-pair cover two role directions
and two states, yielding 288 sessions. Each cross-play observation is
matched to the corresponding self-play mean by game, factorial
condition, realized state, role, and model. These are
external-generalization comparisons, not a second matched-payoff DDD.

\begin{longtable}[]{@{}lrr@{}}
\caption{Cross-play relative to matched self-play in the complementary benchmark.}\tabularnewline
\toprule
Outcome & Cross-play minus matched self-play & 95\% CI \\
\midrule
\endfirsthead
\toprule
Outcome & Cross-play minus matched self-play & 95\% CI \\
\midrule
\endhead
\bottomrule
\endlastfoot
Agreement & +5.03 pp & [1.74, 8.51] \\
Broad-clause agreement & +7.81 pp & [2.26, 13.37] \\
Proposer utility & +0.382 & [0.057, 0.710] \\
Responder utility & +0.325 & [-0.031, 0.696] \\
Social welfare & +0.707 & [0.132, 1.335] \\
Turns & -0.188 & [-0.316, -0.066] \\
\end{longtable}

The broad-clause increase under cross-play indicates that the behavior
is not limited to identical-model linguistic conventions. Because the
design is not factorial within each game, it does not identify a new SOV
DDD.

\section{Statistical Procedure}

\subsection{Weighting}

The matched-payoff analysis averages outcomes at the game-condition-model
level and then gives each base game equal weight. The model-specific
analyses use the same 100 game clusters within each model. The pooled
analysis gives model families equal weight through the balanced design.

\subsection{Bootstrap}

All matched-payoff confidence intervals use a 10,000-replicate
base-game cluster bootstrap. The bootstrap resamples games rather than
sessions, because games are the intended sampling units and all
conditions are crossed within game.

\subsection{Interpretation of Intervals}

The primary interval is claim-defining. Domain intervals are descriptive
because each domain has only ten clusters and domain-specific inference
was not multiplicity-adjusted. Model intervals are reported because
model heterogeneity is central to the claim.

\section{Scope of Inference}

\subsection{Scope}
The pooled DDD is +10.50 percentage points for the payoff-alignment-by-control-by-timing interaction in the tested panel. It is not a target-cell treatment effect, an isolated scalar-SOV effect, or a universal property of LLM negotiation. Predefined explicit denotations do not establish discovery of natural-language ambiguity in open drafting.

\subsection{Welfare Scope}

The option-capture DDD is positive and the responder-utility DDD is negative. The matched experiment does not establish a reliable average
change in overall agreement, proposer utility, or social welfare. The
supported welfare conclusion is therefore asymmetric: semantic option
value changes agreement content and realized option capture, but does
not imply an average welfare or proposer-utility improvement in this
design.

\subsection{Relationship Between the Two Factorial Designs}

The two factorial designs answer related but distinct questions. The
8,320-session benchmark estimates the interaction of an SOV-generating
utility regime with interpretation control and information timing under
fixed wording. The 4,800-session payoff-matched benchmark estimates the
same controller-and-timing-sensitive behavior after preserving statewise
payoff distributions and varying cross-state outcome alignment, which also changes best-fixed values and dominance.
The latter is therefore the more targeted identification design, while
the former provides broader ecological support.

\subsection{Protocol Scope}

ICR assumes correct canonicalization, a sufficiently complete ontology,
verified commitments, and an execution stack that obeys the finalized
object. It does not ensure legal validity, truthful preferences,
authorization, fairness, identity binding, or downstream compliance.

\end{document}